\documentclass[10pt,twocolumn,letterpaper]{article}

\usepackage[pagenumbers]{cvpr} 

\definecolor{cvprblue}{rgb}{0.21,0.49,0.74}
\usepackage[pagebackref,breaklinks,colorlinks,allcolors=cvprblue]{hyperref}

\def\confName{CVPR}
\def\confYear{2027}

\title{VAGA: Towards Scalable Subtask Supervision for Robot Foundation Models}

\author{
Zijing Hu$^{1\,2}$\thanks{Equal contribution. This work was done during Zijing Hu's internship at XIRRA AI.}
\quad
Fengda Zhang$^{3\,*}$
\quad
Kesen Zhao$^{2\,3}$
\quad
Jiachun Pan$^{4}$
\quad
Mingze Zhou$^{1\,2}$
\\
Weijia Wu$^{4}$
\quad
Kun Kuang$^{1}$
\\ {\small
$^1$Zhejiang University,\,
$^2$XIRRA AI,\,
$^3$Nanyang Technological University,\,
$^4$National University of Singapore
}
\\ {\tt\small
zj.hu@zju.edu.cn, 
fdzhang328@gmail.com, 
kunkuang@zju.edu.cn}  
}

\begin{document}

\maketitle

\begin{abstract}
Recent robot foundation models use high-level policies to decompose complex tasks into executable subtasks, reducing the reasoning burden on low-level vision-language-action (VLA) policies. 
However, most existing robot datasets provide only episode-level instructions, lacking the temporally aligned subtask annotations needed to supervise high-level planning and subtask-conditioned action generation. 
Existing approaches based on vision-language models (VLMs) can overlook key events in robot videos, limiting the accuracy of subtask annotations.
To address this issue, we propose Visual Action-Grounded subtask Annotation (VAGA).
Our key insight is that visual observations around changes in the motion patterns of individual robot body parts provide key evidence of task progress. 
VAGA detects visual signal changes to localize action event boundaries, then uses visual evidence from boundary frames to guide a VLM in aggregating action events into subtasks.
Experiments on our human-annotated VAGA-Bench and downstream robot learning tasks demonstrate improved temporal annotation quality and effective supervision for high-level policies, VLA models, and world models.
The project page of this work is available at \url{https://hu-zijing.github.io/VAGA/}.
\end{abstract}
    
\section{Introduction}

Decomposing complex and long-horizon tasks into semantically coherent subtasks provides robot policies with intermediate supervision about task progress and the behavior required at each stage. 
Such supervision is increasingly important for training robot foundation models, including vision-language-action (VLA) models for subtask execution~\cite{intelligence2025pi05,cai2026tau_0,team2026gigabrain,team2025gemini} and world models for predicting subtask outcome~\cite{intelligence2026pi07,team2026gigaworld,zhou2026tau_0,cui2025emu3,li2026xiaomi}.
However, obtaining large-scale, high-quality subtask annotations remains a major bottleneck. 
Manual annotation is expensive, costing up to \$100 per video hour~\cite{wei2026roboatom}, which has motivated growing interest in using large vision-language models (VLMs) for subtask annotation.

\begin{figure*}[h]
    \centering
    \includegraphics[width=1.0\linewidth]{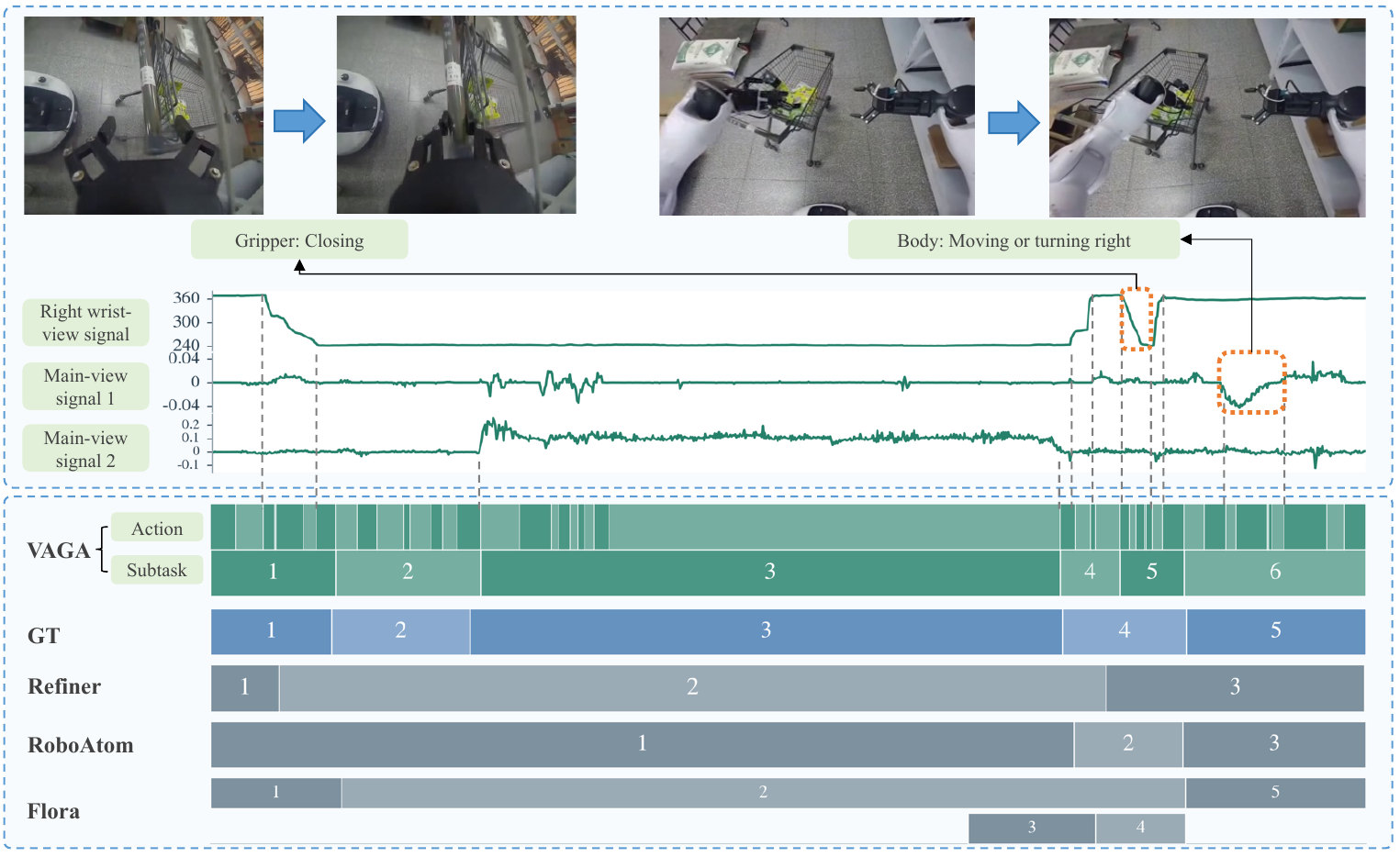}
    \caption{\textbf{Visual Action-Grounded subtask Annotation.} VAGA extracts body-part motion signals from head- and wrist-camera videos and uses changes in these signals to identify action event segments. These intervals are then aggregated into subtasks. The timelines compare VAGA with human annotations (GT), Refiner, RoboAtom, and Flora, illustrating how action events help subtask annotations.
    }
    \label{fig:cover}
\end{figure*}

Existing automatic subtask annotation methods use VLMs to generate subtask instructions and temporal boundaries from robot videos~\cite{macrodata2026_refiner, wei2026roboatom}. 
These methods typically rely on uniformly sampled frames, provided as image sequences or timestamped contact sheets. 
The sampling interval constrains the temporal resolution of the visual evidence available to the VLM, making precise boundary localization challenging.
Even when this temporal resolution is acceptable for robot learning, uniform sampling may miss brief but important events that reveal how a task progresses. 
Without observations of these events, a VLM may misinterpret the current stage of execution and produce incorrect subtask annotations. 
The subtask timelines in \Cref{fig:cover} compare automatic predictions with human annotations (GT) for the same robot demonstration: some predicted intervals span multiple human-annotated subtasks, while some boundaries occur earlier or later than the corresponding transitions in GT.

To address these limitations, we propose \textbf{V}isual \textbf{A}ction-\textbf{G}rounded subtask \textbf{A}nnotation (VAGA). 
To the best of our knowledge, VAGA is the first to formulate subtask annotation as a two-stage process that segments robot videos into action events and then aggregates them into higher-level subtasks. 
Our key observation is that task progress is reflected in the movements of robot body parts, such as the arms, grippers, and waist. 
These movements provide visual signals for locating action events and help VLMs infer task progress. 
Specifically, VAGA extracts motion signals for these robot parts from head- and wrist-mounted camera videos, and further indentifies action event boundaries, without requiring robot action trajectories. 
As a further exploration, we train a boundary detection model that fuses features across views to predict action event boundaries frame by frame, providing an alternative source of action event segments.
The resulting segment boundaries guide the selection of representative video frames, and the VLM uses these cues to compose the action events into subtasks.

To evaluate annotation quality, we introduce a human-annotated benchmark comprising 150 robot demonstrations. 
VAGA outperforms direct VLM annotation, Refiner~\cite{macrodata2026_refiner}, Flora~\cite{leng2026flora}, and RoboAtom-Anno~\cite{wei2026roboatom} on our benchmark. 
To assess the downstream utility of VAGA annotations, we use them to train high-level policies and VLA models, which achieve higher task success rates in the RoboTwin simulation platform. 
The world model fine-tuned with VAGA annotations also achieves higher subtask prediction success than one fine-tuned with annotations from the compared methods. 
These results demonstrate that VAGA annotations provide effective supervision for training robot foundation models.

In summary, our contributions are threefold: (1) We propose VAGA, a two-stage framework that identifies fine-grained action event segments and composes them into subtasks. (2) We develop a boundary detection model that fuses motion-change features across views to localize atomic-event boundaries. (3) We introduce a human-annotated benchmark of 150 robot episodes and demonstrate the effectiveness of VAGA through annotation-quality comparisons and downstream evaluations of high-level policies, VLA models, and world models.

\section{Related Work}

\subsection{Robot Foundation Models}

Robot foundation models are general-purpose models trained on large-scale embodied data, aiming to generalize across tasks and robot embodiments~\cite{firoozi2025foundation,o2024open,bjorck2025gr00t,liu2025rdt}. 
Vision-language-action (VLA) models represent a major approach, which translate language instructions into actions conditioned on visual observations~\cite{ma2026survey,brohan2023rt,kim2024openvla}. 
A common architecture couples a pretrained vision-language model (VLM) with an action expert, where the VLM interprets the instruction and the current environment, and the action expert generates numerical action trajectories for robot execution~\cite{intelligence2025pi05, cai2026xiaomi}. 
To support long-horizon tasks, recent VLA systems incorporate a high-level policy model that decomposes complex goals into sequences of easy subtasks~\cite{intelligence2026pi07,cai2026tau_0,team2026gigabrain}. 
This decomposition reduces the long-horizon reasoning burden on the low-level VLA, allowing it to focus on translating individual subtask instructions into action trajectories.

World models represent another important direction in robot foundation models~\cite{gao2026dreamdojo,ye2026world,li2026causal,zhang2026native}. 
In robot control, they can predict how the environment evolves from the current observation under a specified subtask, providing a mechanism for imagining future interactions~\cite{agarwal2026cosmos,ma2026scaling,team2026advancing}. 
Some approaches combine world-model backbones with action experts to directly generate robot action trajectories~\cite{yuan2026fast}. 
Others integrate world models into VLA systems, where they predict future visual state to help the VLM's reasoning and guide action generation~\cite{intelligence2026pi07}. 
These capabilities support robot foundation models in world prediction, planning and executing complex, long-horizon tasks.

\subsection{Subtask Annotations}
\label{sec:relatedwork_subtask}

Subtask annotations provide supervision for training robot foundation models to predict future states at the subtask level and plan complex tasks.
However, robot datasets typically provide only overall task instructions, and only a few include manually annotated subtasks~\cite{bu2025agibot_iros, choghari2026fineart}.
To address this limitation, recent work has explored automatic subtask annotation.
A straightforward approach is to use general-purpose VLMs to understand robot videos and generate subtask instructions with corresponding temporal intervals.
Refiner~\cite{macrodata2026_refiner} shows that organizing video frames into timestamped contact sheets improves subtask segmentation compared with providing frames as separate images.
RoboAtom~\cite{wei2026roboatom} and Flora~\cite{leng2026flora} further collect annotated datasets and use them to fine-tune open-source VLMs for subtask annotation.
However, accurately localizing subtask boundaries in robot videos remains challenging.

\section{Visual Action-Grounded Annotation}

\subsection{Motivation}

As discussed in \Cref{sec:relatedwork_subtask}, most existing methods rely on VLMs for subtask annotation~\cite{macrodata2026_refiner,wei2026roboatom,leng2026flora}.
These methods typically use uniformly sampled video frames as input, for example, one frame every $0.5$s or $0.2$s.
This limits the temporal resolution of the visual evidence available for localizing subtask boundaries.
Even if this granularity is acceptable for robot learning, uniform sampling may miss visual evidence of critical operations.
Such omissions can cause VLMs to misunderstand task progress, leading to incorrect subtask annotations.

\begin{figure*}[h]
    \centering
    \includegraphics[width=1.0\linewidth]{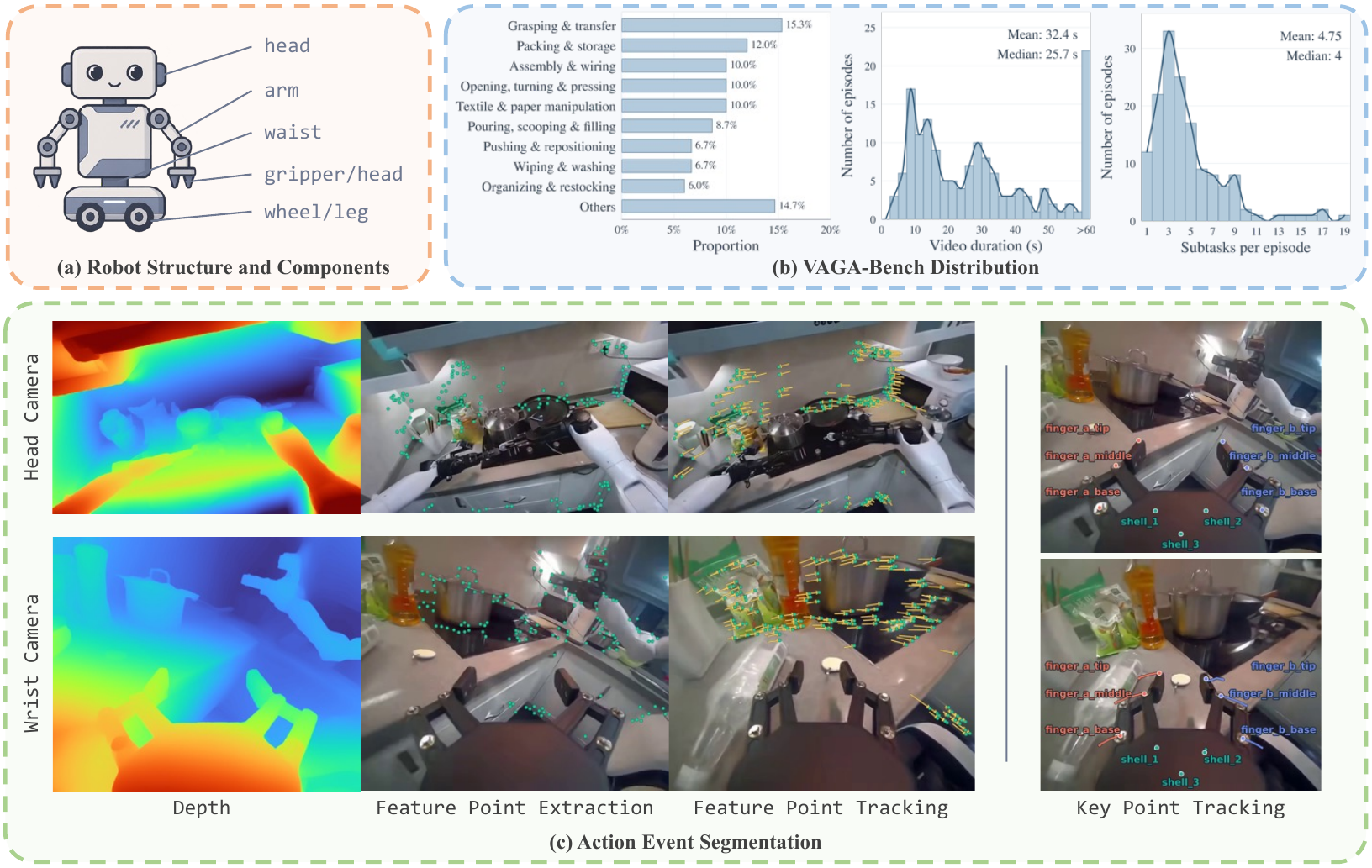}
    \caption{\textbf{Robot Body Parts, VAGA-Bench, and Action Event Segmentation.} (a) Major robot body parts whose movements collectively contribute to task progress. (b) VAGA-Bench contains 150 episodes. The plots show the task-category distribution, video durations, and numbers of subtasks per episode. (c) Visual tracking procedures for the body, arms, and hands in action event segmentation.
    }
    \label{fig:overview}
\end{figure*}

We highlight that visual observations around action event boundaries provide key evidence for understanding task progress.
As illustrated in \Cref{fig:overview}(a), the main parts of a robot include the head, arms, grippers or hands, waist, and wheels or legs, depending on its embodiment.
The robot performs tasks through coordinated joint control across these parts.
The activity of each part can be described by a small set of action patterns, and transitions between patterns often indicate event boundaries.
Observing frames at these boundaries helps recognize how the robot carries out the current task.
Our method therefore first identifies action events from video (\Cref{sec:method_step1}), then use the corresponding visual evidence to guide the VLM in aggregating these events into subtasks (\Cref{sec:method_step2}).

\subsection{Step 1: Action Event Segmentation}
\label{sec:method_step1}

Previous studies also consider robot action events, such as ``pick up'' or ``interact with''~\cite{peng2026cortex,lu2026keypose}.
Existing event definitions incorporate semantic information about the robot's action goals or the objects involved.
We instead define action events in terms of basic motion patterns, such as moving, rotation, and gripper or finger opening and closing.
Event boundaries can therefore be identified by tracking simple visual signals, without relying on VLMs for semantic understanding or visual perception.

\noindent\textbf{Body Tracking.}
We group movements of the head, waist, and wheels or legs under body motion, including lowering, rising, moving forward, moving backward, moving or turning left, and moving or turning right.
We estimate these events from the overall motion of the background in the head-camera view.
For example, a leftward shift of the background suggests that the robot is moving or turning to the right.
As shown in \Cref{fig:overview}(c), to track background motion, we first estimate relative depth using Depth Anything V2~\cite{yang2024depth} and identify distant regions as the background.
We then select feature points~\cite{shi1994good} within these regions and track them using Lucas--Kanade (LK) optical flow~\cite{lucas1981iterative}.
Although individual tracks may be noisy using optical flow, the dominant motion across a large number of background points provides an estimate of the direction of body motion.
We use these motion signals to segment body motion into action events.
Additionally, camera motion may cause some feature points to leave the field of view. 
To maintain continuous tracking of the background, we re-estimate depth and replenish feature points whenever the number of tracked points falls below a threshold.

\noindent\textbf{Arm Tracking.}
The wrist cameras are fixed to the robot's arms and therefore move and rotate with them.
We apply the same background tracking procedure to the left and right wrist-camera views to estimate arm motion.
Although body motion also contributes to the observed background displacement, we find that arm movements typically produce larger displacements than body movements.
We use this difference in magnitude to distinguish arm motion from body motion and segment it into arm action events.

\noindent\textbf{Hand Tracking.}
The hand base remains fixed relative to the wrist camera, providing a stable view for tracking finger motion.
Tracking these finer movements requires greater precision than estimating overall background motion.
As shown in \Cref{fig:overview}(c), we therefore initialize hand joint keypoints in the first frame with a single VLM call.
We then use CoTracker3~\cite{karaev2025cotracker3} to track these keypoints throughout the video and obtain finger-motion signals.
We use these signals to segment hand motion into action events. 

Finally, we take the union of the event boundaries detected for all parts and partition the video accordingly to obtain the final action event segments.

\subsection{Step 2: Event-Guided Aggregation}
\label{sec:method_step2}

In this stage, we use a VLM to aggregate the action event segments into subtasks.

\noindent\textbf{Keyframe Extraction.}
The keyframes consist of three parts.
(1) We include the first and last frames of each segment, which provide direct visual evidence of task execution.
(2) We include frames $0.1$s before and after each segment's final frame to help identify the state immediately before motion ends and capture delayed effects (\textit{e.g.}, the object falling after the gripper opens).
(3) We uniformly sample additional frames within each segment to capture intermediate process, with the number of sampled frames increasing with segment duration.
Following Refiner~\cite{macrodata2026_refiner}, we arrange these keyframes into timestamped contact sheets.

\noindent\textbf{Event Aggregation.}
To further reduce the reasoning burden on the VLM, we also provide the start and end times of each event segment and the corresponding motion labels for individual body parts.
We instruct the VLM to aggregate these segments into subtasks rather than infer temporal boundaries directly from the timestamped contact sheets.
This formulation allows the VLM to use action events from individual body parts to more accurately identify the subtasks performed across consecutive segments.

Meanwhile, we explicitly require the VLM-generated subtask instruction to specify which robot part acts on which object and what action it performs.
Objects must be referred to using descriptions that uniquely identify them in the scene, and these descriptions must remain consistent across subtasks without synonym substitutions.
These requirements ensure that each subtask instruction describes the current goal in sufficient detail and without ambiguity.
For more implementation details of our method, we refer the readers to Appendix~\ref{sec:impl_detail}. 

\subsection{VAGA-Bench and Evaluation}

We construct VAGA-Bench to evaluate subtask annotations across different robot embodiments and task scenarios.
The benchmark contains 150 episodes drawn from 13 open-source datasets, with the data distribution shown in \Cref{fig:overview}(b).
We manually annotate the subtasks in each episode and review the annotations to establish the ground truth for evaluation.
Details of the benchmark and metric computation are provided in Appendix~\ref{sec:bench_detail}.

We evaluate temporal F1 at temporal intersection-over-union (tIoU) thresholds of $0.3$, $0.5$, and $0.7$, together with mean intersection-over-union (mIoU).
\Cref{tab:vaga_bench_results} compares VAGA with direct VLM annotation, Refiner~\cite{macrodata2026_refiner}, RoboAtom-Anno-27B~\cite{wei2026roboatom}, and Flora~\cite{leng2026flora}.
For methods that require an external VLM, we consistently use Gemini 3.8 Flash~\cite{team2023gemini} with the thinking level set to high.
VAGA achieves the highest scores across all four metrics, reaching $65.57\%$ F1@0.5 and $64.51\%$ mIoU.
At the stricter tIoU threshold of $0.7$, VAGA achieves $39.10\%$ F1, compared with $33.41\%$ for Flora.
These results demonstrate that VAGA annotations achieve greater temporal overlap with human annotations.

\begin{table}[t]
\centering
\caption{Subtask annotations of different methods, evaluated on VAGA-Bench. All scores are percentages (\%).}
\label{tab:vaga_bench_results}
\small
\begin{tabular}{@{}lcccc@{}}
\toprule
Method & F1@0.3 $\uparrow$ & F1@0.5 $\uparrow$ & F1@0.7 $\uparrow$ & mIoU $\uparrow$ \\
\midrule
Direct VLM & 67.30 & 51.23 & 27.98 & 36.50 \\
Refiner & 68.92 & 48.86 & 25.89 & 38.11 \\
RoboAtom & 74.39 & 59.71 & 32.46 & 48.85 \\
Flora & 73.98 & 58.92 & 33.41 & 54.27 \\
\midrule
VAGA (Ours) & \textbf{77.02} & \textbf{65.57} & \textbf{39.10} & \textbf{64.51} \\
\bottomrule
\end{tabular}%
\end{table}

\section{Robot Learning with Subtask Supervision}

In this section, we investigate whether VAGA annotations benefit robot learning. 
Specifically, we use VAGA annotations to supervise robot policy learning in \Cref{sec:vla_policy_learning} and world model learning in \Cref{sec:world_model_learning}.

\subsection{Vision-Language-Action Policy Learning}
\label{sec:vla_policy_learning}

\begin{figure*}[t]
    \centering
    \includegraphics[width=1.0\linewidth]{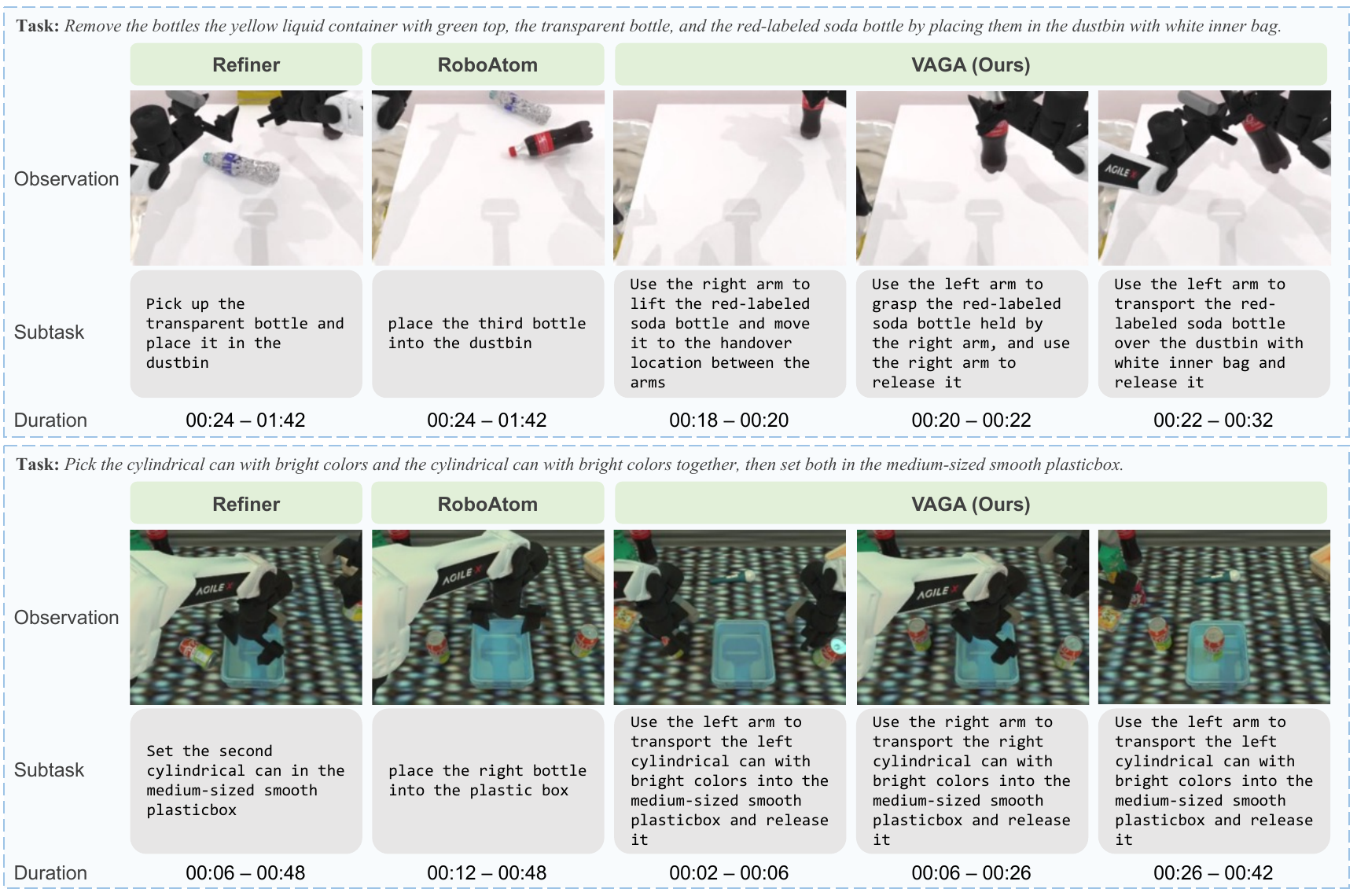}
    \caption{\textbf{Robot Policy Execution with Different Subtask Supervision.} Each method uses a high-level policy and a VLA fine-tuned with its subtask annotations. We show current observations, predicted subtask instructions, and the durations for which the high-level policy maintains the coressponding subtasks. Top: after a bottle slips, the VAGA-trained VLA retrieves it and places it in the dustbin, while the other VLAs repeatedly attempt retrieval without success. Bottom: after a failed placement of the first can, the VAGA-trained high-level policy directs the robot to place the second can and then retrieve the first, whereas the other policies do not return to the unfinished subtask.
    }
    \label{fig:vla_case}
\end{figure*}

We study whether VAGA annotations provide useful supervision for learning robot policies.
An overall task instruction specifies the final goal, but does not explicitly identify which intermediate goal the robot should pursue at current moment.
Subtask annotations provide a fine-grained correspondence between task goals and actions for robot policy learning.
We use this supervision to train a high-level policy model that plans the current subtask, and a low-level VLA model that translates this subtask into robot actions.

\noindent\textbf{Policy Learning.}
We compare VAGA with RoboAtom and Refiner, using the same 27,000 demonstrations covering 50 manipulation tasks from RoboTwin 2.0 datasets~\cite{chen2025robotwin}. 
For each method, we annotate these demonstrations and fine-tune $\pi_{0.5}$~\cite{intelligence2025pi05} with the subtask instructions and corresponding action chunks.
We also train an episode-instruction baseline that uses the overall task instruction for every action chunk.
We exclude Flora from this comparison because it allows temporal overlap between subtasks, making it difficult to determine the appropriate instruction for actions within the overlapping intervals.

To provide subtask instructions at the inference time, each fine-tuned $\pi_{0.5}$ is paired with a high-level policy model.
Given the overall task instruction, the current subtask instruction, and images from the head and two wrist cameras, the high-level policy model predicts the next subtask to execute.
We select Gemma 3 4B~\cite{team2025gemma} as the base model, and fine-tuned it on the subtask annotations. 
The fine-tuning aims to teach the model to maintain the current instruction when the subtask is incomplete and transition to the next one when it is complete.
During execution, we use the high-level policy model to update subtask instruction every two seconds, while the episode-instruction baseline uses the episode instruction throughout the process. 

\noindent\textbf{Evaluation.}
We evaluate the fine-tuned models in RoboTwin~\cite{chen2025robotwin} under clean and randomized conditions.
For each of the 50 tasks, we select five scenes per condition, forming 500 evaluation episodes.
All methods use the same scene seeds and instructions.

\begin{table}[t]
    \centering
    \caption{Task success rates (\%) on RoboTwin. The robot is controlled by the VLA and high-level policy models fine-tuned by the subtask annotations from different methods.}
    \label{tab:vla_policy_learning}
    \small
    \begin{tabular}{lccc}
        \toprule
        Training annotations & Clean$\uparrow$ & Random$\uparrow$ & Overall$\uparrow$ \\
        \midrule
        Episode instruction & 32.4 & 38.4 & 35.4 \\
        Refiner & 35.6 & 38.4 & 37.0 \\
        RoboAtom & 32.0 & 39.2 & 35.6 \\
        \midrule
        VAGA (Ours) & \textbf{36.4} & \textbf{41.6} & \textbf{39.0} \\
        \bottomrule
    \end{tabular}
\end{table}

As shown in \Cref{tab:vla_policy_learning}, VAGA achieves a success rate of $36.4\%$ under clean conditions and $41.6\%$ under randomized conditions. 
These results demonstrate that fine-tuning the high-level policy and VLA on VAGA annotations enables them to achieve higher task success rates when controlling robots in simulation.
We also present two representative cases in \Cref{fig:vla_case}.
In the first case, the robot needs to throw three bottles into a dustbin.
One bottle accidentally slips from the gripper in all three rollouts.
The Refiner- and RoboAtom-trained VLAs spend more than one minute repeatedly attempting to retrieve the dropped bottle without success.
The VAGA-trained VLA retrieves the bottle and throws it into the bin in just 10 seconds.
This suggests that VAGA's finer task segmentation and more detailed subtask instructions help the VLA develop stronger task execution capabilities.
In the second case, the robot needs to place two cans into a plastic box.
All three rollouts include a failed attempt to place the first can.
The Refiner- and RoboAtom-trained high-level policies then instruct the VLA to pick up the second can and never switch back to retrieving the first can throughout the rollouts.
In contrast, the VAGA-trained high-level policy instructs the VLA to retrieve the first can after the second can has been placed into the plastic box.
This case suggests that the VAGA-trained high-level policy can more effectively adapt its subtask decisions to the current observation.

\subsection{World Model Learning}
\label{sec:world_model_learning}

\begin{figure*}[t]
    \centering
    \includegraphics[width=1.0\linewidth]{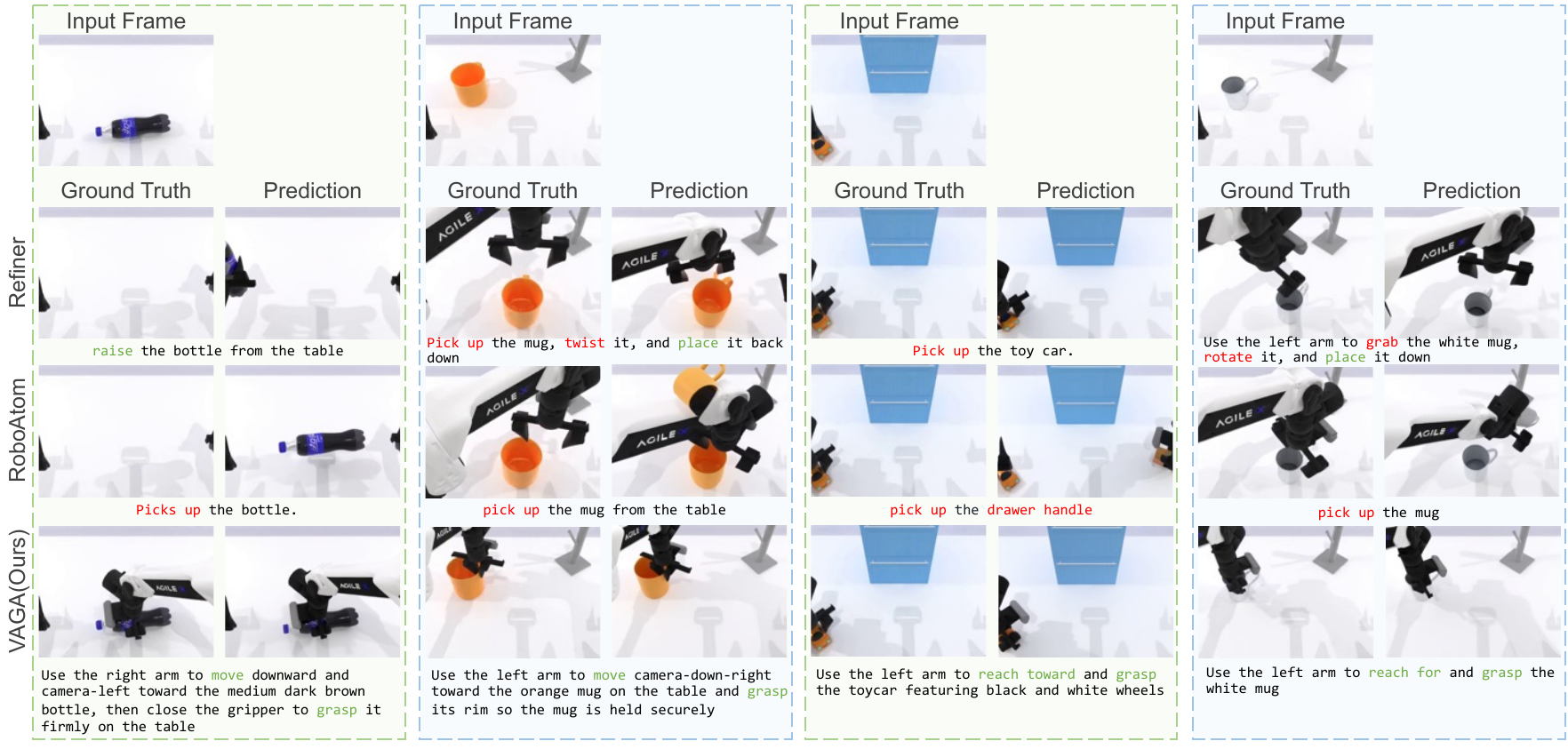}
    \caption{\textbf{World Model Predictions with Different Subtask Supervision.} Each model is fine-tuned using the corresponding method's annotations. These examples illustrate how VAGA's detailed instructions and accurate boundary localization help the world model predict the target state at subtask completion.
    }
    \label{fig:wm_case}
\end{figure*}

We also evaluate whether subtask annotations provide useful supervision for learning the visual consequences of robot actions.
To this end, we train an image-based world model to predict the state at the end of a subtask from a main-camera observation and its instruction.

\noindent\textbf{World Model Learning.}
We compare Refiner~\cite{macrodata2026_refiner}, RoboAtom~\cite{wei2026roboatom}, and our method on the same 27,000 RoboTwin 2.0 demonstrations as \Cref{sec:vla_policy_learning}.
We fine-tune a separate FLUX.2-klein-base-4B~\cite{flux-2-2025} model for each annotation method, using the same optimization settings.
During training, we sample an input frame within each subtask, and use the final frame as the prediction target.
The model is conditioned on the input image and the subtask instruction. 
Although different annotation methods produce different numbers of subtasks, we employ the same number of optimization steps for fine-tuning. 

\noindent\textbf{Evaluation.}
We adopt the 500 RoboTwin test datasets used by the WorldArena evaluation~\cite{shang2026worldarena, shang2026worldarena2}, covering 50 tasks.
Each model is evaluated on the subtasks produced by the same annotation method for the test datasets.
For every test subtask, the model receives its real initial frame and the annotated subtask instruction, to generates the end frame.
Inspired by WorldArena~\cite{shang2026worldarena}, we use Qwen3.8-27B~\cite{qwen38, yang2025qwen3} to judge whether the predicted image establishes the outcome requested by the subtask instruction.
It assesses task-relevant object states and spatial relations, without requiring pixel-level agreement with the real end frame.
This evaluation aims to assess which annotation method can better helps the world model learn to imagine the target state resulting from task completion.

\begin{table}[t]
    \centering
    \caption{World model learning with different subtask annotations.
    Each model is trained and evaluated using the same annotation method.
    Train and Test denote the numbers of subtask examples; success is the VLM-judged completion rate of predicted end states.}
    \label{tab:world_model_learning}
    \small
    \begin{tabular}{lccc}
        \toprule
        Annotation & Train & Test & Success (\%) $\uparrow$ \\
        \midrule
        Refiner & 56,713 & 1,070 & 88.69 \\
        RoboAtom & 66,760 & 1,254 & 88.36 \\
        VAGA (Ours) & 71,451 & 1,365 & \textbf{90.62} \\
        \bottomrule
    \end{tabular}
\end{table}

As shown in \Cref{tab:world_model_learning}, the model trained with our annotations achieves a predicted subtask completion rate of 90.62\%, compared with 88.69\% for Refiner and 88.36\% for RoboAtom.
The improvement is consistent with the motivation for our event-guided annotation: associating a subtask instruction with a coherent event transition in videos can make the requested state change easier to learn.
We present some examples in \Cref{fig:wm_case}.
These qualitative results further illustrate how VAGA's more accurate keyframe localization and more detailed instructions help the world model learn to predict the target state at subtask completion.

\section{Learning to Detect Action Boundaries}

\begin{figure*}[t]
    \centering
    \includegraphics[width=\linewidth]{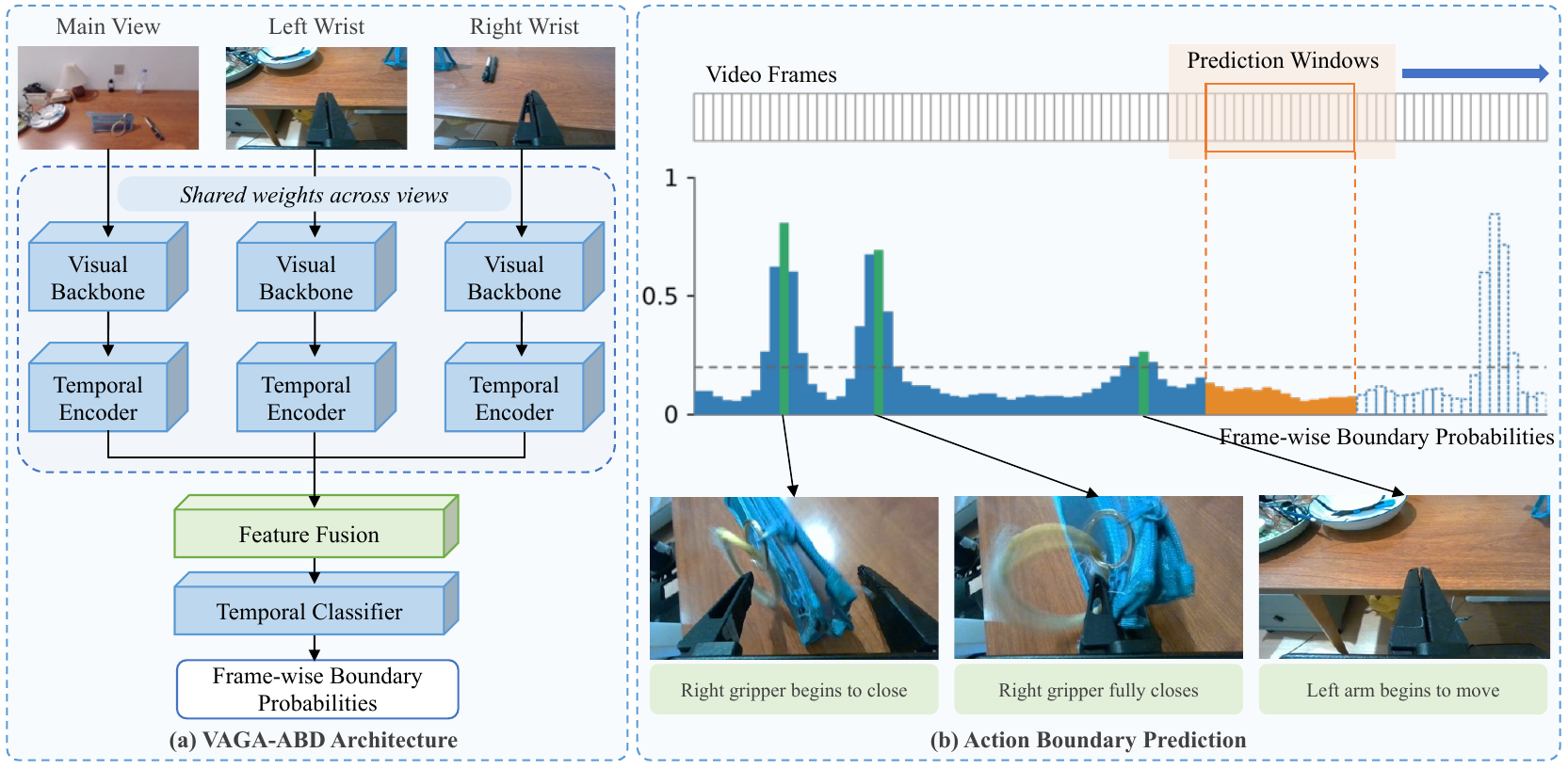}
    \caption{\textbf{VAGA-ABD Architecture and Action Boundary Prediction.} (a) VAGA-ABD fuses features from the main and wrist views to predict frame-wise boundary probabilities. (b) Full-video prediction uses overlapping windows, with local peaks above the threshold selected as action event boundaries.
    }
    \label{fig:actionmodel}
    \vspace{-0.4em}
\end{figure*}

As discussed in \Cref{sec:method_step2}, action event boundaries provide important visual evidence for aggregating action events in subtasks.
However, extracting these boundaries explicitly requires several visual estimators, including depth estimation, background tracking, and hand-keypoint tracking.
We therefore investigate whether a single model can learn to predict action boundaries directly from videos.
Since the action events can be readily identified from visual signals using lightweight models in \Cref{sec:method_step1}, we expect the capability of a lightweight network to be sufficient for this task.
We introduce an \textbf{Action Boundary Detector (VAGA-ABD)}, which takes robot videos and predicts boundary probabilities for every frames.
The predicted boundaries partition the videos into action event segments and provide an alternative source for keyframe extraction.
The architecture and inference process are illustrated in \Cref{fig:actionmodel}.

\subsection{Multi-View Boundary Detection}

\noindent\textbf{Per-View Encoding.}
Inspired by Generic Event Boundary Detection (GEBD)~\cite{shou2021generic,zheng2024rethinking}, we adopt ResNet50~\cite{he2016deep} as the visual backbone of VAGA-ABD.
The inputs consist of a main view and left and right wrist views, which provide complementary observations of the scene and the robot's interactions.
Each view is processed by the same visual backbone and temporal encoder with shared weights.
The visual backbone extracts frame features from the first two residual stages of ResNet50.
The local temporal encoder then examines a $n$-frame window centered on each frame, and combines temporal feature differences and inter-frame similarities to produce an intermediate latent.
As a result, each frame is encoded with its local temporal context.

\noindent\textbf{View Fusion and Prediction.}
We concatenate the latents from three views at each timestamp in a fixed main--left-wrist--right-wrist order, and then project the concatenated representation back to the dimensionality of a single view.
For a missing wrist view, we use a zero feature vector and skip its encoder computation.
This allows the same fusion module to process both single-arm and dual-arm data.
The fused sequence is passed to the temporal classifier, which predicts a boundary probability $p_t$ for each frame $t$.

\subsection{Boundary-Supervised Training}

We collect a set of annotated data using our method. 
Each training episode provides frame-level labels $y_t$, with boundary frames labeled as $1$ and non-boundary frames as $0$.
We apply Gaussian smoothing to these labels to obtain soft targets $\tilde{y}_t$.
The boundary detector is optimized using binary cross-entropy over the supervised frames:
\begin{equation}
    \mathcal{L}_{\mathrm{boundary}}
    = \frac{1}{|\mathcal{C}|}
    \sum_{t\in\mathcal{C}}
    \ell_{\mathrm{BCE}}(p_t,\tilde{y}_t),
    \label{eq:abd_loss}
\end{equation}
where $\ell_{\mathrm{BCE}}$ denotes binary cross-entropy and $\mathcal{C}$ is the set of valid frames in the training episodes.
During training, we sample a temporal window from each episode rather than feed all frames into the model at once. 
Each window consists of supervised frames and additional context frames on both sides.
The loss is computed only on the supervised frames, while the additional context frames provide temporal context for prediction.

\subsection{Full-Video Boundary Prediction}

At inference time, we process the full episode using overlapping windows, with the same number of context frames on each side as in training.
We retain the predictions for the central frames of each window and concatenate them to obtain one boundary probability per frame.
We select local probability peaks whose values are strictly greater than a threshold $\tau$.
The selected frames serve as the boundaries of the action event segments.
VAGA-ABD therefore provides frame-level temporal boundaries directly from video.

As shown in \Cref{fig:actionmodel}(b), VAGA-ABD progressively predicts the frame-wise boundary probabilities. 
These local probability peaks accurately capture changes in the motion states of individual robot parts, such as a gripper beginning to close or an arm starting to move.
Using the same procedure as in \Cref{sec:method_step2}, we aggregate the action event segments predicted by VAGA-ABD into subtasks, achieving an F1@0.3 of $75.49\%$ and an mIoU of $50.46\%$ on VAGA-Bench.
These results demonstrate that even as a lightweight model, VAGA-ABD can recognize visual motion signals and detect action boundaries.

\section{Conclusion}

We presented VAGA for scalable subtask annotation in robot videos. 
Our key motivation is that task progress is reflected in the movements of individual robot parts, and visual observations around action event boundaries provide key evidence for understanding task execution. 
Based on this motivation, VAGA identifies action event intervals from visual motion signals and uses the corresponding keyframes and motion labels to guide a VLM in aggregating these events into subtasks. 
Experiments demonstrate improvements in temporal annotation quality and the effectiveness of VAGA annotations as supervision for high-level policies, VLA models, and world models. 
As a further exploration, we introduced VAGA-ABD to predict frame-wise boundary probabilities directly from multi-view video, providing an alternative source of action event boundaries.
These findings highlight the value of visual action events for constructing subtask supervision for robot foundation models.

{
    \small
    \bibliographystyle{ieeenat_fullname}
    \bibliography{main}
}

\appendix
\clearpage
\setcounter{page}{1}
\maketitlesupplementary

\noindent The \textbf{Appendix} is organized as follows:
\begin{itemize}[leftmargin=*,itemsep=0pt, topsep=0pt]
    \item \textbf{Appendix~\ref{sec:impl_detail}:} We describe visual evidence construction and event aggregation, along with the training settings for robot policies, world models, and VAGA-ABD.
    \item \textbf{Appendix~\ref{sec:eval_detal}:} We detail the benchmark, metrics, and evaluation protocols for robot policies and world models.
    \item \textbf{Appendix~\ref{sec:additional_results}:} We present additional annotation examples and compare the average subtask counts and durations.
\end{itemize}

\section{Implementation Details}
\label{sec:impl_detail}

\subsection{Visual Evidence and Event Aggregation}
\label{sec:aggregation_impl}

\noindent\textbf{Event Records.}
The aggregation stage receives the episode instruction, an ordered sequence of action event records, and the corresponding visual evidence.
Each record contains an event index, its start and end times, its frame interval, a list of body-part motion labels, and the indices of the frames selected to illustrate it.
The selected frames are assembled into the timestamped contact sheets supplied to the VLM, with their frame indices linking each event to its visual evidence.
Motion labels associate a robot part with a detected movement.
An event without motion labels is retained with an empty list, so the records still cover the entire episode.
\Cref{fig:event_record_example} shows an example event record.

\begin{figure}[h]
    \centering
    \fbox{\begin{minipage}{\dimexpr\columnwidth-2\fboxsep-2\fboxrule\relax}
    \small\ttfamily\raggedright
    \{\\
    \hspace*{1em}"fine\_id": "fine\_0007",\\
    \hspace*{1em}"time\_sec": [3.0, 9.0],\\
    \hspace*{1em}"motions": ["right\_arm: moving"],\\
    \hspace*{1em}"start\_frame": 90,\\
    \hspace*{1em}"end\_frame\_exclusive": 270,\\
    \hspace*{1em}"sampled\_frames":\\
    \hspace*{2em}[90, 135, 179, 224, 266, 269, 272]\\
    \}
    \end{minipage}}
    \caption{Illustrative action event record for a 6s interval at 30 FPS. The sampled frames serve as the visual evidence and are assembled into the contact sheets.}
    \label{fig:event_record_example}
\end{figure}

\noindent\textbf{Visual Evidence Sampling.}
The keyframe extraction in \Cref{sec:method_step2} combines three types of main-view observations: event endpoints, boundary context, and intermediate process frames.
The first and last frames show the state at the start and completion of an event.
Nearby context helps identify the state immediately before motion ends and any delayed effects afterward.
The intermediate frames show how the action unfolds between the endpoints.
\Cref{tab:event_frame_sampling} specifies the positions sampled within each event.
Positions 0 and 1 denote its first and last visible frames; the remaining positions provide intermediate observations.
Longer events receive more samples, up to nine positions, each mapped to the nearest video frame.
The 0.1s boundary-context observations described in \Cref{sec:method_step2} supplement these within-event samples.
Context can be shared across consecutive events because the end of one event is the start of the next.

\begin{figure}[t]
    \centering
    \includegraphics[width=\linewidth]{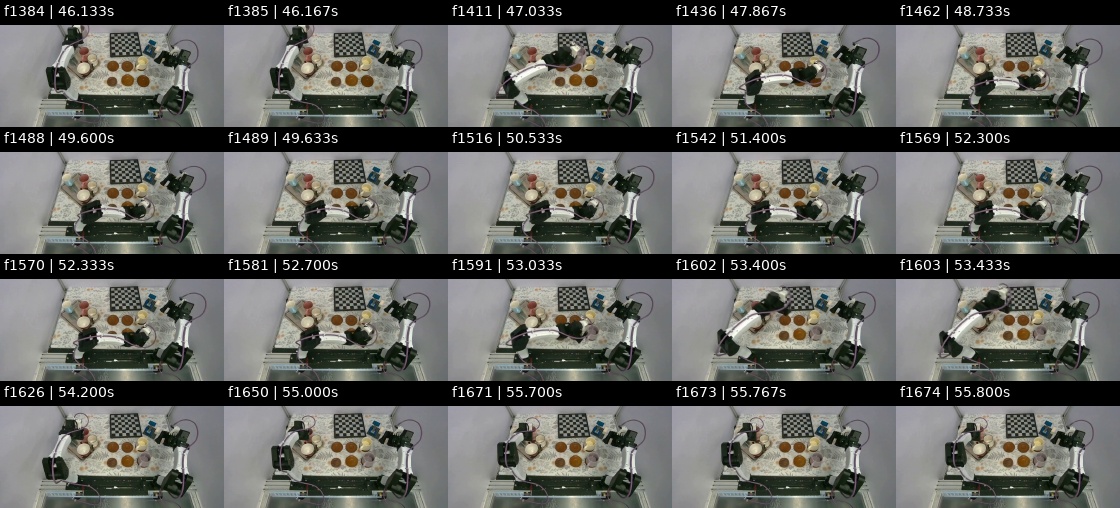}
    \caption{An example main-view contact sheet. Selected frames are arranged from left to right and top to bottom, with frame indices and timestamps linking them to the event records.}
    \label{fig:contact_sheet_example}
\end{figure}

\begin{table}[t]
    \centering
    \caption{The sampled frames for action events of different durations. Positions are normalized from 0 (the first frame) to 1 (the last frame) within each event.}
    \label{tab:event_frame_sampling}
    \small
    \begin{tabular}{@{}lp{0.7\columnwidth}@{}}
        \toprule
        Event duration $d$ & Within-event positions \\
        \midrule
        $d<1$\,s & $0,\;1/2,\;1$ \\
        $1\leq d<3$\,s & $0,\;1/3,\;2/3,\;1$ \\
        $3\leq d\leq10$\,s & $0,\;1/4,\;1/2,\;3/4,\;1$ \\
        $10<d<20$\,s & $0,\;0.05,\;0.2,\;0.5,\;0.8,\;0.95,\;1$ \\
        $20\leq d<40$\,s & $0,\;0.05,\;0.2,\;0.35,\;0.5,\;0.8,\;0.95,\;1$ \\
        $d\geq40$\,s & $0,\;0.05,\;0.2,\;0.35,\;0.5,\;0.65,\;0.8,\;0.95,\;1$ \\
        \bottomrule
    \end{tabular}
\end{table}

To construct the contact sheets, we collect the selected frames from all events, remove duplicates, and sort them chronologically.
Each frame is resized to a width of 224 pixels while preserving its aspect ratio and labeled with its frame index and timestamp.
We then place the frames from left to right and top to bottom in sheets of up to four rows and five columns.
The frame indices in each event record identify its corresponding images in these sheets.
\Cref{fig:contact_sheet_example} shows an example main-view contact sheet.

\noindent\textbf{Step 1.5: Wrist-View Contact Annotation.}
We optionally supplement the event aggregation with contact information from the wrist cameras.
This step identifies which objects each hand or gripper contacts and when the contact occurs, providing additional information for interpreting the robot's interactions and tracking overall task progress.
When enabled, an independent VLM inference is performed on wrist-camera contact sheets to identify contact events, each represented by the corresponding arm, the objects involved, and the associated start and end timestamps.

In the wrist-camera contact sheets, wrist-camera videos are sampled at 0.5s intervals, and each sampled frame is resized to a width of 224 pixels while maintaining its original aspect ratio. 
For single-arm episodes, the sampled frames are organized into contact sheets with four rows and five columns, accommodating up to 20 timestamps per sheet. 
For dual-arm episodes, the corresponding left- and right-wrist frames at each timestamp are concatenated horizontally, resulting in a combined image width of 448 pixels. 
The resulting image pairs are then organized into contact sheets with four rows and three columns, accommodating up to 12 timestamps per sheet.
The contact records are subsequently provided to the event aggregation period, together with the action event records and main-view contact sheets, enabling it to associate observed body-part movements with interactions involving specific objects.

\noindent\textbf{Structured Subtask Output.}
The VLM groups consecutive action events into subtasks and writes an instruction for each group.
A subtask starts with its first event and ends with its last event.
Every event belongs to exactly one subtask, so the resulting annotations cover the episode without gaps or overlaps.
All these annotations are generated together during event aggregation.

\subsection{Robot Policy Learning}
\label{sec:policy_impl}

\noindent\textbf{Low-Level Policy Fine-Tuning.}
We initialize every VLA from the same pretrained $\pi_{0.5}$ checkpoint and use identical action normalization and optimization settings.
Given a training example beginning at frame $t$, we condition the model on the instruction of the subtask containing $t$ and supervise its original 50-action chunk.
If the chunk crosses a subtask boundary, its subtask instruction remains that of the first frame.
The episode-instruction baseline uses the same examples but always receives the overall task instruction.
All variants use the same shuffled frame-indexed sampling procedure.
We fine-tune the full policy and evaluate the checkpoint at 36,000 optimization steps for every method.
\Cref{tab:policy_optimization} summarizes the training settings.

\noindent\textbf{High-Level Policy Fine-Tuning.}
We train the high-level policy to decide whether to keep the current subtask instruction or advance to the next one.
The model receives three synchronized camera images, the overall task instruction, the robot type, and the current subtask instruction.
If the images show that the current subtask remains appropriate and is still being executed, the model should return its instruction unchanged.
If the images indicate that the current subtask has been completed or execution has already advanced to the next subtask, the model should predict the next subtask instruction.
We supervise these two decisions with \emph{within-subtask} and \emph{transition} examples.
For both types, we sample the observation images from a subtask interval $i$ with instruction $u_i$.
A within-subtask example supplies $u_i$ as the current instruction and uses the same $u_i$ as the target, teaching the model to retain an instruction that matches the observed stage of execution.
A transition example instead supplies the preceding instruction $u_{i-1}$ while the observation is already from interval $i$. 
Its target is $u_i$, teaching the model to update an instruction that is behind the observed progress.
We construct one record of each type per subtask interval, giving the two types equal representation in the training dataset.

The model is supervised to return only a JSON object containing the selected subtask instruction.
We use the same prompt for all annotation methods, as shown in \Cref{fig:planner_prompt}.
We initialize the model from Gemma~3~4B~\cite{team2025gemma}, freeze its vision encoder, and fine-tune the language model and visual projector with BF16 precision and a maximum sequence length of 8,192 tokens.

\begin{table}[t]
    \centering
    \caption{Optimization settings for robot policy learning.}
    \label{tab:policy_optimization}
    \small
    \setlength{\tabcolsep}{4pt}
    \begin{tabular}{@{}lcc@{}}
        \toprule
        Setting & VLA & High-level policy \\
        \midrule
        Initialization & $\pi_{0.5}$ & Gemma 3 4B \\
        Optimizer & AdamW & AdamW \\
        Global batch size & 256 & 32 \\
        Peak learning rate & $2.5\times10^{-5}$ & $10^{-5}$ \\
        Warmup steps & 1,000 & 500 \\
        Learning-rate decay & Cosine & Cosine \\
        Weight decay & $10^{-10}$ & $10^{-2}$ \\
        Gradient clipping norm & 1 & 1 \\
        Optimization steps & 36,000 & 42,520 \\
        \bottomrule
    \end{tabular}
\end{table}

\noindent\textbf{High-Level Policy Optimization Steps.}
Different annotation methods produce different numbers of subtask intervals, so a full pass over each method's records would yield different numbers of updates.
We instead use 4,252 updates per training epoch and 10 epochs for every high-level policy, with a global batch size of 32.
This gives all methods the same number of training updates despite differences in their subtask counts.

\begin{figure*}[t]
    \centering
    \fbox{\begin{minipage}{\linewidth}
    \small
    \raggedright
    You are the high-level planner for a robot. Use the current camera images and the input state to return the subtask the robot should execute now. The input state contains overall\_task, robot\_type, and the current subtask with instruction.

    \medskip
    The images show the scene at the same time from the main camera, left wrist camera, and right wrist camera.

    \medskip
    Ground decisions in the observed scene. The overall\_task defines the intended goal; it is not evidence that anything has happened. The current subtask describes an intention, not an achieved result.

    \medskip
    First assess the current observation. Identify the task-relevant objects, their current locations and relations, and what the robot is currently doing.
    \begin{itemize}[nosep,leftmargin=*]
        \item At initialization, the input subtask has an empty instruction. Select the first subtask.
        \item If the current subtask remains appropriate and is still being executed, copy its instruction exactly.
        \item If the current subtask is complete, provide the next subtask.
    \end{itemize}

    \medskip
    Return exactly one JSON object with this structure:\\
    \texttt{\{"subtask": \{"instruction": "<subtask instruction>"\}\}}
    \end{minipage}}
    \caption{Shared system prompt for high-level policy training and inference. Each input provides the three current images and a state containing the overall task, robot type, and current subtask instruction.}
    \label{fig:planner_prompt}
\end{figure*}

\subsection{World Model Learning}
\label{sec:wm_impl}

\begin{figure}[t]
    \centering
    \fbox{\begin{minipage}{0.92\linewidth}
    \small
    \raggedright
    Robot embodiment: \texttt{\{robot\_type\}}\\
    Edit the image to show the scene after completing this action: \texttt{\{subtask\_instruction\}}
    \end{minipage}}
    \caption{Shared text prompt for world model training and inference. The placeholders are replaced by the robot type and the corresponding method's subtask instruction.}
    \label{fig:wm_prompt_structure}
\end{figure}

\noindent\textbf{Data Preparation.}
We use the RoboTwin demonstrations described in \Cref{sec:vla_policy_learning}.
Before training, we identify the WorldArena test episodes in this collection by their original task names and episode IDs, and remove them from the training data.
This ensures that no frames from a test episode are used for training.
Each remaining demonstration is divided into non-overlapping intervals according to its subtask annotations.
We discard intervals containing only one frame because they cannot provide separate input and target images.

\noindent\textbf{Training Examples.}
For each subtask, we select an input frame uniformly at random from its interval, excluding the last frame.
The last frame is the target image that the model learns to generate.
Both images come from the main camera at their original resolution of $320\times240$.
The text prompt describes the robot type and the subtask to perform, using the subtask instruction produced by the corresponding annotation method.
\Cref{fig:wm_prompt_structure} shows the text prompt.

\noindent\textbf{Optimization steps.}
All models are initialized from the same FLUX.2-klein-base-4B checkpoint~\cite{flux-2-2025}.
We fine-tune the full diffusion transformer while keeping the text encoder and variational autoencoder fixed.
The training steps is determined by 10 epochs over VAGA's 71,451 training examples.
With a global batch size of 8, each epoch requires $\lceil71{,}451/8\rceil=8{,}932$ updates.
Refiner and RoboAtom use their own annotated examples for the same number of updates.
The remaining settings are summarized in \Cref{tab:wm_impl}.

\subsection{VAGA-ABD}
\label{sec:abd_impl}

\noindent\textbf{Data Preparation.}
We use action event boundaries generated by VAGA as supervision for the boundary detector.
Episodes are assigned to training, validation, and test splits before temporal windows are sampled.
The main view defines the frame timeline, and each wrist view is aligned by selecting the nearest frame in time.
This preserves the main-view frame rate while allowing cameras with different frame rates to provide synchronized inputs.
Frames are resized to $224\times224$ and normalized using ImageNet statistics.
For single-arm data without an explicit wrist-side designation, the available wrist view is assigned to the left-wrist position.
Missing wrist views are excluded from encoding and represented by zero features during fusion.

\begin{table}[t]
    \centering
    \caption{Optimization settings for world model learning.}
    \label{tab:wm_impl}
    \small
    \setlength{\tabcolsep}{4pt}
    \begin{tabular}{lc}
        \toprule
        Setting & Value \\
        \midrule
        Initialization & FLUX.2-klein-base-4B \\
        Trainable module & Diffusion transformer \\
        Image resolution & $320\times240$ \\
        Optimizer & AdamW \\
        Learning rate & $10^{-5}$ \\
        Weight decay & $10^{-2}$ \\
        Global batch size & 8 \\
        Optimization steps & 89,320 \\
        Mixed precision & BF16 \\
        Guidance scale & 4 \\
        \bottomrule
    \end{tabular}
\end{table}

\noindent\textbf{Network Configuration.}
We build on EfficientGEBD~\cite{zheng2024rethinking}, using the first two residual stages of ResNet50 and a local temporal encoder with a 17-frame window.
The temporal encoder produces a 512-dimensional latent for each view and timestamp.
The three latents are concatenated and projected from 1536 to 512 dimensions by a temporal convolution followed by ReLU.
The visual backbone is initialized with ImageNet-pretrained weights, while the remaining modules are initialized randomly.

\noindent\textbf{Optimization.}
Each frame window contains up to 100 supervised frames and 10 additional context frames on each side, giving at most 120 input frames per view.
Only the supervised frames contribute to the loss.
The optimization settings are summarized in \Cref{tab:abd_impl}.

\begin{table}[t]
    \centering
    \caption{VAGA-ABD training and inference settings.}
    \label{tab:abd_impl}
    \small
    \begin{tabular}{lc}
        \toprule
        Setting & Value \\
        \midrule
        Input resolution & $224\times224$ \\
        Temporal encoder window & 17 frames \\
        Supervised frames per window & 100 \\
        Context frames on each side & 10 \\
        Gaussian target standard deviation & 1 frame \\
        Optimizer & AdamW \\
        Initial learning rate & $10^{-4}$ \\
        Weight decay & $10^{-4}$ \\
        Training epochs & 15 \\
        Gradient clipping norm & 5 \\
        Mixed precision & FP16 \\
        Inference threshold $\tau$ & 0.2 \\
        \bottomrule
    \end{tabular}
\end{table}

\noindent\textbf{Full-Video Inference and Event Aggregation.}
To process a full video, we divide it into consecutive groups of up to 100 frames and predict boundary probabilities for each group.
We include up to 10 additional frames before and after each group to provide temporal context, but keep only the predictions for the group itself.
Concatenating these predictions gives one boundary probability for every frame in the video.
We select a frame as a boundary when its probability forms a local peak above $\tau=0.2$.
The selected boundaries divide the video into action event segments, which are passed to the event-guided aggregation procedure in \Cref{sec:method_step2}.
The VLM receives the start and end times of each segment and the selected video frames, and aggregates consecutive segments into subtasks.
No body-part motion labels are supplied, since VAGA-ABD predicts only temporal boundaries.

\section{Evaluation Details}
\label{sec:eval_detal}

\subsection{Benchmark Details}
\label{sec:bench_detail}

\noindent\textbf{Benchmark Coverage.}
\Cref{tab:benchmark_sources} gives the contribution of each source dataset.
The benchmark comprises 150 distinct episodes spanning 22 robot embodiment and end-effector groups.
There are 107 dual-arm episodes with main, left-wrist, and right-wrist views, and 43 single-arm episodes with a main view and one wrist view.
The episodes contain 80.95 minutes of video and 712 annotated subtasks, averaging 4.75 subtasks per episode.
Video durations range from 4.1 to 139.4s, with a mean of 32.38s and a median of 25.67s.

\begin{table}[t]
    \centering
    \caption{VAGA-Bench sources and camera coverage. Three-view episodes provide the main view and both wrists; two-view episodes provide the main view and one wrist.}
    \label{tab:benchmark_sources}
    \small
    \setlength{\tabcolsep}{3pt}
    \begin{tabular}{@{}lrrr@{}}
        \toprule
        Dataset & Episodes & 3-view & 2-view \\
        \midrule
        RH20T~\cite{fang2024rh20t} & 26 & 0 & 26 \\
        RoboCOIN~\cite{wu2025robocoin} & 24 & 24 & 0 \\
        AgiBotWorld2026~\cite{bu2025agibot_iros} & 16 & 16 & 0 \\
        AgiBotWorld-Beta~\cite{bu2025agibot_iros} & 13 & 13 & 0 \\
        RoboMIND~\cite{wu2024robomind} & 13 & 10 & 3 \\
        RDT-1B~\cite{liu2025rdt} & 11 & 11 & 0 \\
        Galaxea Open-World~\cite{jiang2026galaxy} & 10 & 10 & 0 \\
        OpenXE~\cite{o2024open} & 9 & 3 & 6 \\
        ABC-130K~\cite{allshire2026scalable} & 7 & 7 & 0 \\
        MolmoAct2~\cite{fang2026molmoact2} & 7 & 4 & 3 \\
        DROID~\cite{khazatsky2024droid} & 5 & 0 & 5 \\
        HABIT~\cite{song2026habit} & 5 & 5 & 0 \\
        RealSource World~\cite{realsourceworld} & 4 & 4 & 0 \\
        \midrule
        Total & 150 & 107 & 43 \\
        \bottomrule
    \end{tabular}
\end{table}

\noindent\textbf{Temporal Annotation Metrics.}
We convert all annotations to half-open intervals in seconds.
For two intervals $G$ and $P$, temporal intersection-over-union is
\begin{equation}
    \operatorname{tIoU}(G,P)
    = \frac{|G\cap P|}{|G\cup P|},
    \label{eq:temporal_iou}
\end{equation}
where $|\cdot|$ denotes duration.

For each episode and threshold $\theta\in\{0.3,0.5,0.7\}$, we find a chronological one-to-one matching between predicted and ground-truth intervals, requiring each matched pair to have $\operatorname{tIoU}\geq\theta$.
Each matched pair is counted as a true positive (TP), while unmatched predicted intervals and ground-truth intervals are counted as false positives (FP) and false negatives (FN), respectively.
For each threshold $\theta$, we aggregate the numbers of TP, FP, and FN across all evaluated episodes and compute the F1-score as
\begin{equation}
    \mathrm{F1}_{\theta}
    = \frac{2\mathrm{TP}_{\theta}}
    {2\mathrm{TP}_{\theta}+\mathrm{FP}_{\theta}+\mathrm{FN}_{\theta}},
    \label{eq:temporal_f1}
\end{equation}
where $\mathrm{TP}_{\theta}$, $\mathrm{FP}_{\theta}$, and $\mathrm{FN}_{\theta}$ denote the total numbers of true positives, false positives, and false negatives at threshold $\theta$, respectively.

In addition to F1-score, we evaluate temporal localization quality using mean temporal Intersection over Union (mIoU). 
For each evaluation episode $i$, we perform a separate chronological one-to-one matching between predicted and ground-truth intervals, without imposing a minimum tIoU threshold. 
The matching, denoted by $M_i^*$, is selected to maximize the sum of tIoU values across all matched pairs. 
Let $N_i$ denote the number of ground-truth intervals in episode $i$, and let $\mathcal{E}$ denote the set of evaluated episodes. 
We compute mIoU as
\begin{equation}
\mathrm{mIoU}
= \frac{\displaystyle\sum_{i\in\mathcal{E}}
\sum_{(G,P)\in M_i^*}\operatorname{tIoU}(G,P)}
{\displaystyle\sum_{i\in\mathcal{E}}N_i}.
\label{eq:temporal_miou}
\end{equation}
Here, $G$ and $P$ denote a ground-truth interval and its matched predicted interval, respectively. 
Ground-truth intervals without a matched prediction contribute zero to the numerator but are still included in the denominator.

\begin{figure*}[t]
    \centering
    \fbox{\begin{minipage}{\linewidth}
    \small
    \raggedright
    You evaluate whether a predicted robot scene shows the completion of a specified subtask.

    \medskip
    Subtask instruction:\\
    \texttt{\{instruction\}}

    \medskip
    Three images follow, in this order:\\
    1. Real start: the scene before this subtask.\\
    2. Real end: the observed scene at the end of this subtask, used as a reference.\\
    3. Predicted end: the generated scene to evaluate.

    \medskip
    Judge the PREDICTED END against the subtask instruction, using the real start and real end to identify the relevant objects, spatial relations, and intended change. Return success=1 when the predicted end establishes the requested task outcome; otherwise return success=0.

    \medskip
    Evaluate task-relevant object states and relations, not pixel-level similarity, background style, or small irrelevant appearance differences. Do not require an exact copy of the real end. Evaluate what the final image establishes.

    \medskip
    Return only a JSON object:\\
    \texttt{\{"success": 0,}\\
    \texttt{\quad "reason": "A short explanation grounded in the task-relevant visible state."\}}
    \end{minipage}}
    \caption{Shared prompt for judging predicted subtask completion. The placeholder \texttt{\{instruction\}} is replaced with the corresponding subtask instruction, followed by the three images in the stated order.}
    \label{fig:wm_judge_prompt}
\end{figure*}

\noindent\textbf{Evaluation Scope.}
We use the predicted time intervals as returned by the model, without modifying their temporal boundaries. 
In particular, we do not snap interval endpoints to ground-truth boundaries, fill gaps between intervals, or truncate predictions to ground-truth active periods. 
Overlapping predictions are also retained as separate intervals, including parallel intervals produced by Flora~\cite{leng2026flora}, and are evaluated under the same one-to-one matching criterion.

\subsection{Robot Policy Evaluation}
\label{sec:policy_eval}

\noindent\textbf{Scene Conditions.}
We evaluate all policy variants on the same 50 tasks as in training, using five scene seeds per task under each of the Clean and Random conditions.
Clean uses RoboTwin's clean scene configuration and seen instruction templates.
Random uses randomized backgrounds, distractor objects, table heights, and lighting, together with unseen instruction templates.
Lighting is sampled at initialization and remains fixed during a rollout.
The head-camera position perturbation is also disabled in both conditions.

\noindent\textbf{Shared Evaluation Scenes.}
We screen candidate scenes using RoboTwin's scripted expert to exclude invalid or infeasible initializations.
Rejected candidates are replaced until each task--condition pair has five accepted scenes.
The resulting scene seeds and episode instructions are fixed and shared across methods (\textit{i.e.}, the scene acceptance does not depend on a learned policy's success).
Each rollout starts from a fresh simulator instance, with scene and policy random seeds controlled consistently across methods.

\noindent\textbf{Policy Execution and Planning.}
At the beginning of each episode, the high-level policy receives the three current camera observations and an empty subtask instruction, and generates an initial subtask instruction.
This instruction is then passed to the VLA model.
The VLA predicts a sequence of 50 actions, of which only the first 33 are executed before new observations are collected and the high-level policy is queried again.
The remaining 17 predicted actions are discarded.
Each action advances the simulator by 0.06s, resulting in a replanning interval of 1.98s.
This interval is measured in simulation time, which remains unchanged during model inference.
The episode-instruction baseline follows the same action prediction and execution schedule, but uses the original episode-level instruction throughout the rollout.

\noindent\textbf{Success Judgement.}
An episode ends when RoboTwin's task-specific success condition is satisfied or its action-step limit is reached.
Success is determined by the environment, not by the high-level policy or a separate VLM judge.
The success rates in \Cref{tab:vla_policy_learning} use a fixed denominator of 250 episodes per condition and 500 overall.

\subsection{World Model Evaluation}
\label{sec:wm_eval}

\noindent\textbf{Independent Subtask Predictions.}
We use the 500 held-out RoboTwin episodes described in \Cref{sec:world_model_learning}, with each model evaluated on its corresponding method's subtask annotations.
For every retained subtask, generation starts from its real initial image $I_{s_i}$ and the annotated instruction $u_i$.
Each prediction is independent: a generated image is never used as the input to the next subtask.
The real end image is reserved for evaluation and is not provided to the world model during generation.

\begin{figure*}[t]
    \centering
    \includegraphics[width=\linewidth,height=0.9\textheight,keepaspectratio]{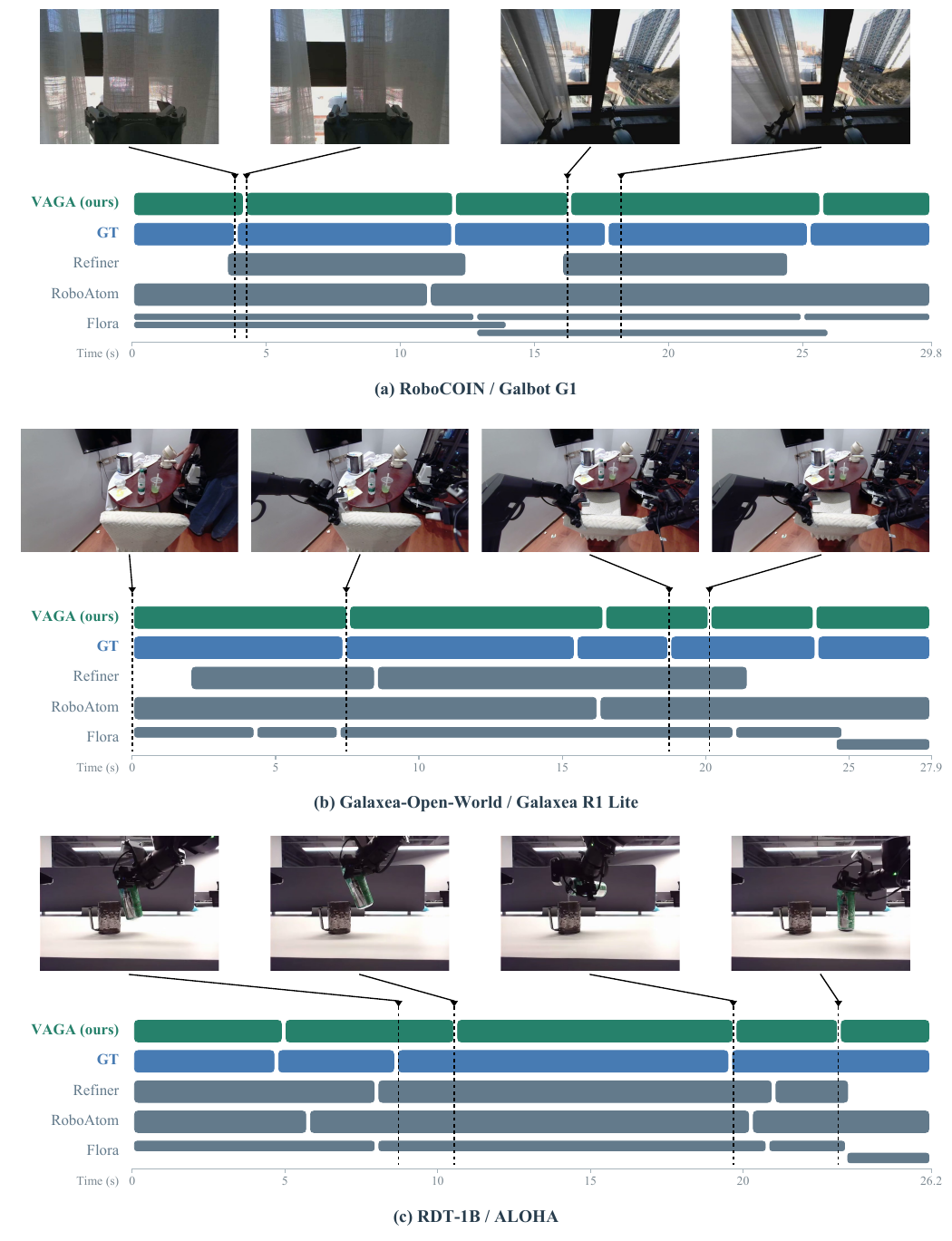}
    \caption{\textbf{Additional subtask annotation examples on VAGA-Bench.} Each example shows some important frames and the subtask timelines for VAGA, GT, Refiner, RoboAtom, and Flora. Black arrows and dashed lines indicate the timestamps of the selected frames. Overlapping Flora segments are displayed on separate tracks.}
    \label{fig:appendix_subtask_cases}
\end{figure*}

\noindent\textbf{Reference-Guided Completion Judgment.}
We use Qwen3.8-27B with the same prompt and decoding settings for all annotation methods.
The evaluator receives the subtask instruction and three images in a fixed order: the real initial image, the real end image, and the predicted end image.
The real images provide context for identifying the relevant objects, spatial relations, and intended state change.
The evaluator assigns a binary success label to the predicted image and returns a short explanation.
We enable thinking with medium reasoning effort.
The complete evaluation prompt is reproduced in \Cref{fig:wm_judge_prompt}.

\noindent\textbf{Metric Aggregation.}
For annotation method $m$, let $\mathcal{S}_m$ be the set of test subtasks with valid predictions and binary judgments, and let $y_i\in\{0,1\}$ be the judgment for subtask $i$.
We compute the completion rate as
\begin{equation}
    \mathrm{Success}_m
    = \frac{1}{|\mathcal{S}_m|}\sum_{i\in\mathcal{S}_m}y_i.
    \label{eq:wm_completion_rate}
\end{equation}
Every evaluated subtask contributes equally, and the rate is pooled over all test episodes rather than averaged over per-episode percentages.

\section{Additional Results and Analysis}
\label{sec:additional_results}

\begin{figure}[t]
    \centering
    \includegraphics[width=\linewidth]{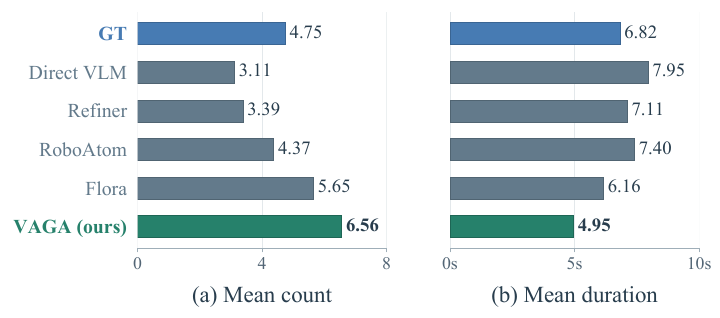}
    \caption{\textbf{Mean subtask counts and durations on VAGA-Bench.} Subfigure (a) reports the mean number of subtasks per episode. Subfigure (b) reports the mean duration over all subtasks.}
    \label{fig:subtask_statistics}
\end{figure}

\subsection{Subtask Annotation Examples}
\label{sec:annotation_examples}

\Cref{fig:appendix_subtask_cases} compares subtask annotations for three episodes: curtain manipulation with Galbot G1~\cite{wu2025robocoin}, chair manipulation with Galaxea R1 Lite~\cite{jiang2026galaxy}, and pouring with ALOHA~\cite{liu2025rdt}.
The selected keyframes are displayed alongside the timelines at their corresponding timestamps, allowing readers to visually compare the predicted boundaries with the observed actions and ground-truth annotations.

Some boundary discrepancies arise from different ways of grouping the same sequence of action events into subtasks. 
In \Cref{fig:appendix_subtask_cases}(a), VAGA groups the initial right-hand grasp with the reaching motion in the first subtask, whereas the ground truth (GT) assigns the grasp to the subsequent subtask, which also includes pulling the curtain. 
Both annotations provide reasonable ways of segmenting the video, resulting in slightly different subtask boundaries.

\subsection{Subtask Counts and Durations}
\label{sec:subtask_statistics}

\Cref{fig:subtask_statistics} summarizes the average number of subtasks per episode and the mean subtask duration for each method.
Subtask counts are averaged across episodes, while durations are averaged across all individual subtasks.
Overlapping intervals produced by Flora are treated as separate subtasks.
Across the evaluated episodes, VAGA produces an average of 6.56 subtasks per episode with a mean duration of 4.95s, compared with 4.75 subtasks and 6.82s for GT.
Direct VLM and Refiner produce fewer subtasks per episode (3.11 and 3.39, respectively) and correspondingly longer mean durations (7.95s and 7.11s, respectively).
These results indicate that VAGA generally yields a finer-grained temporal segmentation.

\end{document}